\documentclass[11pt]{article}

\usepackage[preprint]{acl}

\usepackage{times}
\usepackage{placeins}
\usepackage{latexsym}
\usepackage[normalem]{ulem}
\usepackage{siunitx}
\usepackage{outlines}
\usepackage[T1]{fontenc}
\usepackage[utf8]{inputenc}

\usepackage{microtype}

\usepackage{inconsolata}

\usepackage{graphicx}
\usepackage{tikz}
\usepackage{outlines}
\usetikzlibrary{tikzmark,decorations.pathreplacing,calc}

\newlength{\algtextwidth}
\usepackage{tikz}
\usetikzlibrary{tikzmark,decorations.pathreplacing,calc}
\newcommand{\paperlink}[1]{\href{https://#1}{\nolinkurl{#1}}}
\makeatletter
\newcommand{\plainfootnote}[1]{\begingroup
  \long\def\@makefntext##1{\noindent ##1}%
  \urlstyle{same}\renewcommand{\thefootnote}{}\footnotetext{#1}\endgroup}
\makeatother

\newlength{\bracew}
\newlength{\bracet}
\newcommand{\algbrace}[3]{%
  \draw[line cap=round,line join=round]
    let \p1=(pic cs:s1), \p2=(pic cs:#1), \p3=(pic cs:#2),
        \n1={\x1+\algtextwidth-1.85em}, \n2={\y2+0.7em}, \n3={\y3-0.15em},
        \n4={(\n2+\n3)/2}, \n5={\bracew}, \n6={\x1+\algtextwidth-1.85em+\bracet} in
    (\n1,\n2) -- (\n6,\n2)
      .. controls (\n6+\n5,\n2) and (\n6+\n5,\n2) .. (\n6+\n5,\n2-\n5)
      -- (\n6+\n5,\n4+\n5)
      .. controls (\n6+\n5,\n4) and (\n6+\n5,\n4) .. (\n6+2*\n5,\n4)
      .. controls (\n6+\n5,\n4) and (\n6+\n5,\n4) .. (\n6+\n5,\n4-\n5)
      -- (\n6+\n5,\n3+\n5)
      .. controls (\n6+\n5,\n3) and (\n6+\n5,\n3) .. (\n6,\n3) -- (\n1,\n3)
    (\n6+2*\n5,\n4) node[right=4pt,text width=0.25\textwidth,align=left]{#3};%
}
\usepackage{siunitx}
\usepackage{makecell}
\title{\ours:\\ Pretraining Data Mixture through Metadata Community Detection} 

\author{Chloe Eggleston \; Obed Junias \; Maria Leonor Pacheco \\
  University of Colorado Boulder \\
  \texttt{\{chloe.eggleston, obed.junias, maria.pacheco\}@colorado.edu}
  }
\newcommand{\ours}{\textsc{CommunityMix}}
\newcommand{\na}{\textcolor{gray!50}{—}}
\usepackage{booktabs}
\usepackage{amsmath}
\usepackage{pifont}
\usepackage{enumitem}
\usepackage{amssymb}% http://ctan.org/pkg/amssymb
\newcommand{\cmark}{\ding{51}}%
\newcommand{\xmark}{\ding{55}}%
\usepackage{colortbl}
\usepackage{multirow}
\usepackage{xcolor}
\usepackage[linesnumbered,ruled,vlined]{algorithm2e}

\SetCommentSty{mycommfont}

\SetKwInput{KwInput}{Input}                % Set the Input
\SetKwInput{KwOutput}{Output}              % set the Output

\begin{document}
\maketitle
\begin{abstract}
Pretraining data mixture methods rely on \textit{domains}, subsets of the pretraining data whose proportion weights are to be optimized.
Methods to induce these domains range from using each constituent corpus as a domain to imposing them from an external taxonomy using a classifier, yet neither of these adapts to the structure of the corpora themselves.  
We propose \ours, a mixture method that partitions pretraining corpora based on their metadata. 
We find that common pretraining corpora are organized along text-assortative metadata networks, which can produce meaningful domains through the nested stochastic block model. 
Optimizing on domains from Reddit's affiliation network and C4's webgraph outperforms both their unmixed distributions and classifier-based methods on DataComp-LM CORE, while also enabling fine-grained analysis of which regions of each corpus drive downstream behaviors.\plainfootnote{\textbf{Code:} \paperlink{github.com/blast-cu/communitymix}}
\end{abstract}

% BEGIN HIGHLY LLM ASSISTED FORMATTING

\begin{algorithm*}[t!]
\DontPrintSemicolon
\SetArgSty{textnormal}
\KwInput{Corpus $\mathcal{C}$ with $N$ tokens, Metadata feat $E(u,v)$, Task suite $\mathcal{T}$, Text similarity  \textsc{sim}$(\mathcal{C}_i,\mathcal{C}_j)$.}
\setlength{\rightskip}{0.3\textwidth}%
\setlength{\algtextwidth}{\dimexpr\linewidth-\rightskip\relax}%
\tikzmark{s1}\textbf{Require:} $E(u,v)$ correlated with $\textsc{sim}(\mathcal{C}_{u},\mathcal{C}_{v})$.\;
Search community detection methods $M$ and network configs $c$ for $M_c$ with max Baker-Hubert $\gamma(\text{same\_cluster}(u,v),\ \textsc{sim}(\mathcal{C}_{u},\mathcal{C}_{v}))$.\;
Induce domains $\mathcal{D}$ through $M_c$ inference.\;
Pretrain $3(|\mathcal{D}|+1)$ models with proportions $p_k$, sampled from $C_{\mathcal{D}}$.\tikzmark{e1}\;
\tikzmark{s2}Evaluate proxy models on $\mathcal{T}$, and for each task $t \in \mathcal{T}$, denote its rel. dispersion as $\mathcal{S}_t$. Retrain $n\geq5$ proportions on $n\geq5$ seeds, and for each task $t$, denote its avg. rel. standard deviation as $\mathcal{N}_t$.\;
Order tasks by descending $\mathcal{S}_t/\mathcal{N}_t$ and concatenate until their cumulative macro average decreases. Denote the resulting task set $\mathcal{T}_{\text{filter}}$.\tikzmark{e2}\;
\tikzmark{s3}For each task $t \in \mathcal{T}_{\text{filter}}$, regress model $\hat{f}_t(p) = c_t +\exp(A_t^{\mathsf{T}}p)$ on proportions $p_k$ and bits-per-byte $y_{t,k}$.\;
Optimize for proportion $p_{\text{opt}}$ that minimizes average predicted task bits-per-byte using convex solver with $\lambda=0.05$ penalty.\tikzmark{e3}\;
\KwRet proportion $p_{\text{opt}}$
\begin{tikzpicture}[remember picture,overlay]
  \path let \p1 = (pic cs:s1), \p2 = (pic cs:e1) in
    node[fill=white, blend mode=multiply, rounded corners=2pt,
         inner sep=0pt, anchor=north west,
         minimum width=\algtextwidth+0.8em,
         minimum height=\y1-\y2+3.2ex]
      at (\x1-0.4em, \y1+2.4ex) {};
  \algbrace{s1}{e1}{\textbf{our contribution}}
  \algbrace{s2}{e2}{\citep{heineman2025signalnoiseframeworkreducing}}
  \algbrace{s3}{e3}{\citep{chen2026olmixframeworkdatamixing}}
\end{tikzpicture}
\caption{\ours.}
\label{algo}
\end{algorithm*}

% END HIGHLY LLM ASSISTED FORMATTING

\section{Introduction}
Pretraining data composition substantially affects language model performance~\cite{dclm,wettig2025organize}. Dataset mixture methods improve upon naive training of language models by optimizing sampling mixture proportions over domains present within the larger corpus \citep{doremi}. Recent work formulates this as a regression problem: given a set of $m$ domains $\mathcal{D}=\{D_1,D_2,\cdots D_m\}$, train proxy models on different mixtures, fit a regression over the resulting benchmark performance, and solve for the optimal token allocation $N_1, N_2\cdots N_m$ via convex optimization \citep{regmixarxiv,chen2026olmixframeworkdatamixing}.

\begin{figure}[t!]
    \centering
    \includegraphics[width=\linewidth]{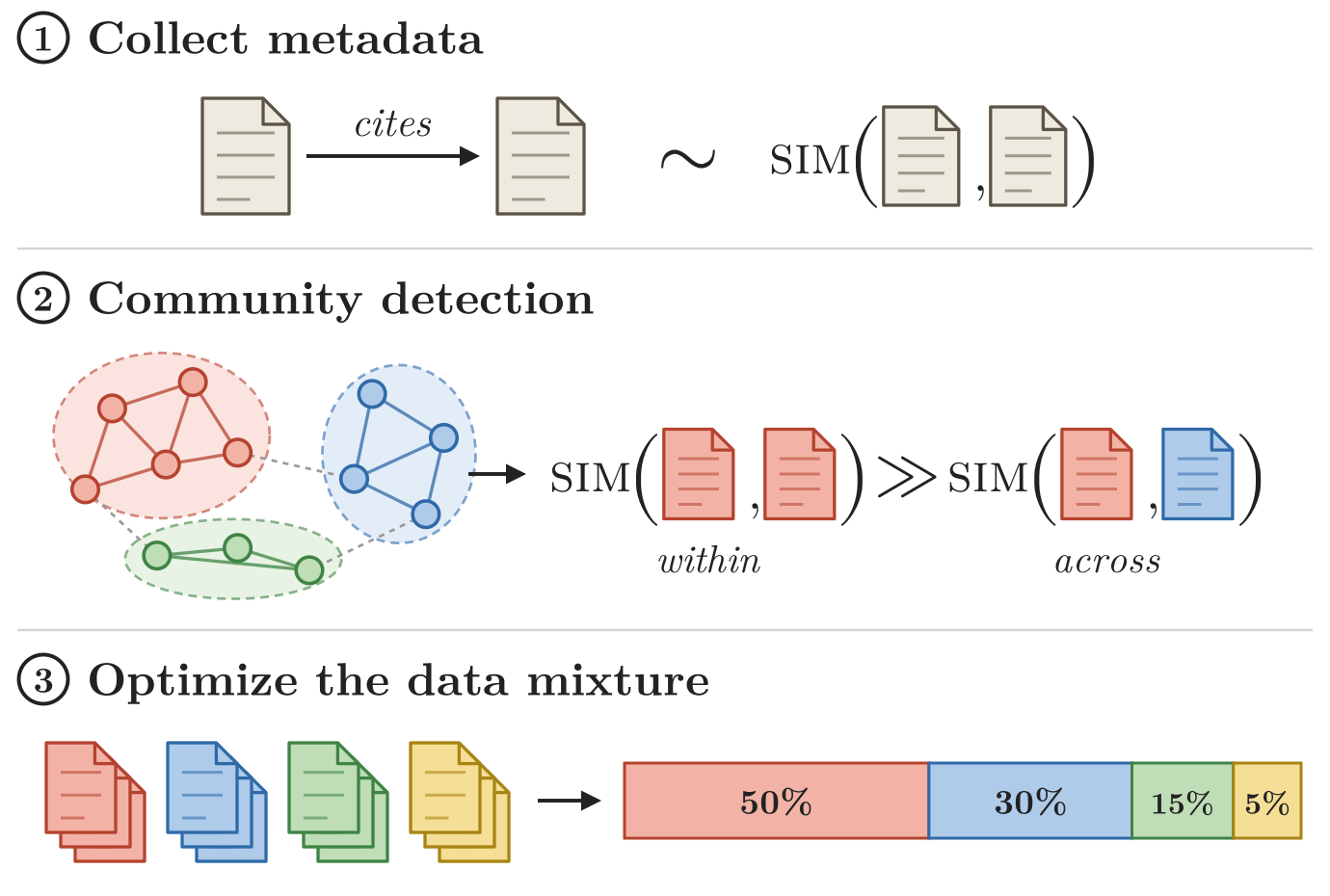}
    \caption{\ours's three steps: (1) construct a network from relevant corpus metadata, (2) detect communities such that text is more similar within communities than across, and (3) optimize the mixture over induced communities via swarm search and regression.}
    \label{fig:communitymix}
\end{figure}

These approaches, however, raise a methodological concern. The notion of \textit{domain} lacks a consistent definition across the literature. Early methods were constrained to the 22 corpora that make up ThePile \citep{pile}, treating each data source as an implicit domain \citep{doremi,regmixarxiv, ge2025bimixbivariatedatamixing}. In contrast, recent methods construct domains from classifiers applied to the entire corpora \citep{wettig2025organize}. The former approach requires practitioners to rely upon domains as broad as the entirety of CommonCrawl, failing to distinguish, for example, between legal filings and personal blogs. 
The latter, on the other hand, imposes a fixed set of domains, classifying documents into predetermined topics even when they may be ill-suited for the corpora they are being applied to.
In short, neither learns from the corpora's own structure.

These corpora, however, originate from and are distributed according to metadata structure. Commonly used pretraining corpora are derived from complex systems such as the web, citation networks, and social platforms, each of which includes metadata that encodes how documents are related. For example, web crawls yield hyperlink graphs with well-studied community structure \citep{girvan2002community-c,newman2004finding-c,blondel2008fast-c,traag2019louvain-c}, and text similarity has been shown to mix assortatively along their edges \citep{docnets}. Similar relationships between language and network structure have also been observed in citation networks \citep{cocitation,small1978cited-c} and social networks \citep{lames, loyalty}. Despite this, the data mixture literature has not exploited metadata clustering for domain construction. We argue that this is an untapped opportunity: community detection on these networks provides a principled, corpus-adaptive alternative to predefined taxonomies.

To address this, we propose~\ours, a data mixture method that constructs domains via community detection on corpus metadata. We apply it to a webgraph induced from the C4 corpus \citep{raffel2023exploringlimitstransferlearning} and an affiliation network from the Reddit Pushshift dataset \citep{Baumgartner_Zannettou_Keegan_Squire_Blackburn_2020}, two graph structures commonly studied in network science and computational sociolinguistics~\citep{Albert1999, tendrils,structure,loyalty,lucy-bamman-2021-characterizing}. In both cases, we detect communities with the degree-corrected nested stochastic block model~\citep{nsbm}, which recovers a hierarchy of communities at multiple resolutions.

We evaluate \ours~using the Olmix regression-and-optimization framework~\citep{chen2026olmixframeworkdatamixing} with task-level denoising following \citet{heineman2025signalnoiseframeworkreducing}. We report results on the DataComp-LM Core suite~\citep{dclm}, a set of reasoning and knowledge tasks designed to measure the impact of pretraining data decisions, and show that training on our induced domains outperforms the unmixed distribution and the fixed topic taxonomy of WebOrganizer~\citep{wettig2025organize}. Bootstrap resampling over smaller runs confirms these gains hold beyond run-level noise, and they largely persist when we scale to billion-parameter models.

We also show that the community hierarchy recovered by the block model gives an interpretable, high-resolution view of the corpus with respect to the regressed tasks, surfacing testable hypotheses about model behavior. We test one with an ablation study on a region of our web data and find evidence that physical commonsense is related to web text about interacting with the world.

We conclude by arguing that metadata should play a broader role in pretraining data curation, since using it is competitive with methods that discard it while also serving both language model engineering and the science of language models, and outline future directions.
\section{Related Work}

\paragraph{Mixture optimization} Correlations between task performance and pretraining data were investigated prominently in \citet{dsirarxiv}, which proposed n-gram similarity between tasks and pretraining data as a mechanism behind downstream performance, and \citet{doremi} which showed that optimizing mixtures could speed up training. \citet{regmixarxiv} framed mixture selection as a regression problem, fitting it on a swarm of small proxy models and transferring the best predicted mixture to a larger model. \citet{ye2025datamixinglawsoptimizing} studied different regression forms for this problem, deriving data mixing laws. \citet{chen2026olmixframeworkdatamixing} compared the behavior of these regression approaches across optimizers, data repetition, and the number and parameter size of proxy runs. They also introduced the mixture reuse problem, in which new data is added to an already optimized mixture while retaining near-optimality without full recomputation.

\paragraph{Domain construction} The mixture optimization methods above mostly inherit their domains from dataset splits, such as those in The Pile \citep{pile}. \citet{wettig2025organize} and \citet{diao2025nemotronclimb} instead construct domains using the content of the documents themselves, with the former training a classifier over a manually defined taxonomy and the latter applying k-means to document embeddings followed by iterative pruning. Both approaches treat documents as independent and partition them by their text alone, discarding the metadata that records how documents are related.

\paragraph{Network structure in pretraining} While the data mixing literature has not exploited metadata clustering for domain inference outright, it has explored using webgraph centrality as a heuristic for quality. These approaches follow the rationale of PageRank \citep{page1998pagerank}, that the central component of the web holds more relevant, and ultimately higher quality, text than the periphery. This was brought into the pretraining literature by \citet{dclm}, who reported a negative result when using PageRank directly. Concurrently with our work, \citet{badoni2026hubsfringespretrainingdata} reported positive results for curation using alternative centrality metrics.
\section{\ours~}

\ours~is a data-mixture framework with three steps, illustrated in Figure~\ref{fig:communitymix}. 
First, we collect metadata that correlates with language content and use it to construct a network whose structure is \textit{assortatively mixed} with respect to language (i.e., edges are more likely to fall between linguistically similar nodes than between random pairs). 
Assortativity, following the aforementioned mixing pattern, allows for the network structure to act as a proxy for the text distribution, enabling a means to cluster this higher-dimensional language content using lower-dimensional metadata signal.
Community detection then provides for an intuitive partitioning scheme, with each detected community forming a domain. 
Because these communities are learned rather than imposed, they need not align with any hand-specified taxonomy or large coarse categorization from prior work. Moreover, the application of the nested stochastic block model allows for varying degrees of granularity to be specified.
To complete the mixture method proper, we train a swarm of small language models on mixtures over these domains, regress downstream performance on mixture weights, and solve for the final mixture by convex optimization.
\begin{table}[b!]
    \resizebox{\columnwidth}{!}{%
    \centering
    \begin{tabular}{llcc}\toprule
         Corpus&  Network& Homophily & Random\\\midrule
         C4&  Dir (Link)&  \makecell{$\mu_{2g}=0.392$\\$\sigma_{2g}=0.108$} & \makecell{$\mu_{2g}=0.318$\\$\sigma_{2g}=0.117$}\\
         Wikipedia&  Dir (Link)& \makecell{$\mu_{e}=0.567$\\$\sigma_{e}=0.136$} & \makecell{$\mu_{e}=0.385$\\$\sigma_{e}=0.057$}\\
         \midrule
         & & \multicolumn{2}{c}{ Correlations}\\
         \midrule
 Reddit& Aff (User,sub)& \multicolumn{2}{c}{$r_{2g}=0.333$, $\rho_{2g}=0.330$} \\
 StackEx& Aff (User,dom.)& \multicolumn{2}{c}{$ r_{e} = 0.276, \rho_{e} = 0.255$}\\ \bottomrule
    \end{tabular}}
    \caption{We sample edges in the directed C4 and Wikipedia inlinks. Across these edges we calculate the feature homophily of the language content with respect to either bigram KL divergence ($2g$) or embedding similarity ($e$), and compare to a sample of any two nodes. For the affiliation networks, we compare the weights of their one-mode projections to the strengths of their text content correlations. Both of these act as measures of network assortativity and are all significant via the Welch's $t$ test or the correlations.}
    \label{corrs}
\end{table}

\subsection{Network Construction}

Open pretraining corpora are predominantly sourced from the web and structured data \citep{pile, dolma}, in part because these sources admit easy collection at scale, whether by crawling hyperlinks or by iterating over the structured fields of database records. As a byproduct, they retain traces and artifacts of their original function. Repositories of user-generated content record authorship and organize their content with tags; academic, legal and patent databases are connected by citations; and the web itself is connected by hyperlinks. Citation and hyperlink structure naturally form directed networks, while authorship and tagging yield affiliation networks, bipartite between contributors and the groups they belong to~\citep{structure}. We list pretraining corpora with these structures in Appendix \ref{metadata}.

Documents that are connected by metadata fields tend to use similar language. Pages that link to each other, or posts from the same users, often cover related topics in similar ways. We search candidate metadata fields for this assortative mixing, build networks from those that exhibit it, and cluster those networks. This way, we are clustering the text itself, without ever comparing documents directly. We can measure this assortativity through feature homophily, the tendency of linked nodes to have similar content, for example by comparing the $n$-gram similarity of linked subcorpora against unlinked subcorpora, or the embedding distance across edges against random node pairs. Table \ref{corrs} shows this property on two directed networks, where we sample edges, and two affiliation networks, where we correlate the edge weights of their one-mode projection with text similarity.

\begin{figure}[h!]
    \centering
    \includegraphics[width=0.95\linewidth]{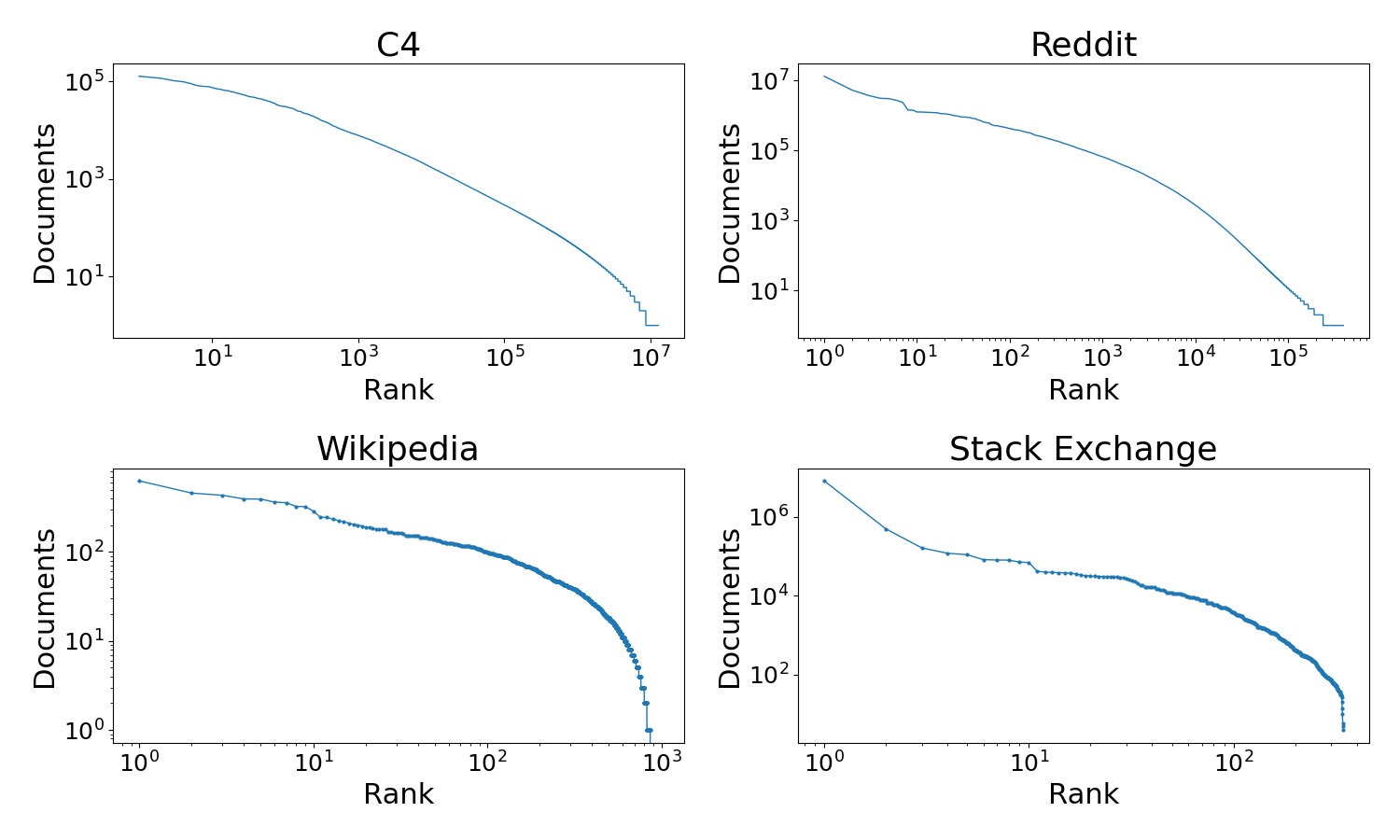}
    \caption{Rank-frequency log-log plots of C4 (documents per URL domain),  Reddit (documents per subreddit), Wikipedia (documents directly descended from second-order page categories) and StackExchange (documents per subdomain).}
    \label{longtails}
\end{figure}

For efficiency, the metadata networks may need to be substantially smaller than the corpus itself. This can be achieved by merging nodes (e.g., collapsing the pages of a website into a single node) or through one-mode projection for bipartite networks. Fortunately, real world metadata is reliably long-tailed \citep{longtail}, so a small number of high-degree nodes account for a large proportion of a corpus's tokens. We validate this property for all four networks in Figure \ref{longtails}, demonstrating that truncating to a tractable node set retains an adequate number of documents and thus tokens.

\subsection{Community Detection}

Given a metadata network, we then partition it into communities and treat each induced community as a domain. This step is where the domains \ours~mixes over are actually defined.
For our domains to be usable, they should be measurably different in terms of language content, and this should be measurable at corpus scale.

The first requirement comes from how the mixture is ultimately
selected~(Sec. \ref{sec:optimization}). \citet{dsirarxiv} observed that downstream task performance can be predicted from a pretraining corpus's n-gram content, and \citet{regmixarxiv} extended this by framing mixture selection as a regression problem. 
When domains overlap in language content, their weights may be less independent predictors in a regression.
This collinearity is an inherent risk in regression design, obscuring the relationship between the language features with domains and their influence on performance~\citep{colinear}. Well-separated domains are thus necessary for the regression to meaningfully identify signal.

However, community detection is not guaranteed to cluster language in this manner, even when assortatively mixed. \citet{groundtruth} argue that metadata grounds at most one of many community structures inferable from a network, so language-assortativity may not always be prioritized. For example, regional court hierarchies in legal caselaw, or institutional cliques in scientific literature, may be featured along the partition instead. We therefore search over community detection methods and their hyperparameters, selecting the partition that best separates language under a clustering metric. 

Given our second requirement, we use the Baker-Hubert $\gamma$ index~\citep{bakerhubert} as our metric for tractability. $\gamma$ compares concordant pairs $s^{(+)}$, where within-cluster distance is smaller than across-cluster distance, against discordant pairs $s^{(-)}$ where the opposite is the case, and acts as an intrinsic metric of clustering quality \citep{aucc}. The index ranges from $-1$ to $1$, with higher values indicating better-separated clusters. 

\begin{equation*}
\gamma = \frac{s^{(+)}-s^{(-)}}{s^{(+)}+s^{(-)}}
\end{equation*}

Vector-based criteria such as Calinski-Harabasz or Davies-Bouldin require cluster centroids, but $n$-gram vocabularies grow roughly linearly with document count~\citep{Ross1960TypetokenM,Heaps1978InformationRC} and mean-pooled embeddings over large clusters are uninformative, so neither centroid is usable at this scale. The Baker-Hubert $\gamma$ index operates on an arbitrary distance matrix and so it admits cheaper measures, such as bucketed $n$-gram KL divergence~\cite{dsirarxiv} and mean pairwise embedding similarity. Because $\gamma$ is defined over pairs rather than points, pairs can be sampled from each cluster rather than evaluated exhaustively.
\subsection{Mixture Optimization}\label{sec:optimization}
We inherit our optimization scheme from Olmix~\cite{chen2026olmixframeworkdatamixing}. Given $k$ communities, we train a swarm of $3(k+1)$ proxy models on mixtures sampled from a Dirichlet prior over the communities. Following the ``dense'' prior variant of Olmix, we require every community to receive a mixture weight of at least 0.0001.

Each proxy is a 136M-parameter NanoChat model~\citep{nanochat} trained at 100 tokens per non-embedding parameter \citep{kaplan2020scalinglawsneurallanguage, chen2026olmixframeworkdatamixing}. We evaluate on the DataComp-LM CORE suite \citep{dclm}, a common suite of multiple-choice and language-modeling tasks used to study language model scaling.

To prevent noisy, uncorrelated tasks from skewing the optimization, we apply a task-level denoising step following the framework of \citet{heineman2025signalnoiseframeworkreducing}. We measure each task's signal as the relative dispersion of final performance across the swarm, and its noise as the relative standard deviation across reruns with different seeds\footnote{\citet{heineman2025signalnoiseframeworkreducing} list three sources of noise (initialization, data order, and last checkpoint variance) all correlated at $r \sim 0.9$. We use initialization.}. We then greedily search for the task subset that optimizes cumulative signal-to-noise ratio. We optimize on this subset and hold out the rest until evaluation.

We then fit a log-linear regression from mixture weights to bits-per-byte (BPB) on the filtered tasks, regularized with $\lambda=0.05$, and obtain the final mixture by minimizing predicted BPB over the simplex. Finally, we train and evaluate a 1.12B-parameter NanoChat model on this mixture.

\subsection{Algorithm}

Algorithm~\ref{algo} formalizes \ours. Line 1 requires the construction of a metadata network whose edges are assortative with respect to the text of their nodes, measured by n-gram divergence or embedding distance. Lines 2-3 search over community detection methods and network configurations, keep the partition with the highest $\gamma$, and treat its communities as domains. Lines 4-8 train the proxy swarm and solve for the mixture, using the task denoising of~\citet{heineman2025signalnoiseframeworkreducing} and the optimization of~\citet{chen2026olmixframeworkdatamixing}.

\section{Experiments} \label{sec:results}
We apply \ours~to the Dolma versions of the C4 and Pushshift Reddit datasets and evaluate against both their unmixed distributions and WebOrganizer.\footnote{Due to Reddit comments' shorter lengths, we use a sequence length of 512 and truncate CORE's few-shot count accordingly. See Appendix \ref{reddit512} for more details.} 
\subsection{Experimental Settings}

\subsubsection{Network Construction}\label{sec:exp_network_construction}

\paragraph{C4}
We construct metadata networks from the C4 corpus using the Feb/Mar/Apr 2019 Common-Crawl domain-level webgraph, truncating the dataset after its top 10,000 domains, yielding $\sim$25 billion tokens, and constructing edges based on directed edge presence in said graph. 

\paragraph{Reddit} For Reddit Pushshift, we truncate to the top 10,000 subreddits, yielding 66 billion tokens. For edge construction, we follow established practice in network science~\citep{loyalty} and computational sociolinguistics~\citep{lucy-bamman-2021-characterizing}. 
We consider a user \textit{loyal} to a given subreddit if they have at least ten top-level comments in it, and extending this definition, we denote users as \textit{coloyal} to the subreddits in which they meet the loyalty threshold. From Pushshift, we count the loyal users $|\mathrm{usr}_i|$ of each subreddit and the coloyal users $|\mathrm{usr}_i \cap \mathrm{usr}_j|$ of each subreddit pair. These counts let us one-mode project the affiliation network of millions of users onto the aforementioned 10,000 subreddits. We weight edges by the Jaccard index of user overlap in the undirected network and by  conditional probability in the directed one.

In both cases, we compute the bigram KL divergences between pairs of nodes, hashing bigrams into 2M buckets for efficiency following \citet{dsirarxiv}. These divergences confirm that both networks are assortative (Table \ref{corrs}). 

\subsubsection{Community Detection} \label{tab:hyperparams}
\paragraph{C4} We apply the nested degree-corrected stochastic block model \citep{nsbm} as implemented in \verb|graph-tool|. Since the CommonCrawl webgraphs only retain whether two domains are linked, and not how often, its edges have no weights to vary or threshold. Our search therefore covers only edge direction, \{\verb|undirected|, \verb|directed|\}.

\paragraph{Reddit} We search over both \{\verb|undirected|, \verb|directed|\} and \{\verb|weighted|, \verb|unweighted|\}, as we have edge weights due to the one-mode projection. We search over edge weight threshold in \{1\%, 2.5\%, 5\%, 7.5\%, 10\%\}, to prevent full density due to the presence of bot accounts. 

We present the results of the full sweeps for both in Appendix \ref{app:full-sweep}'s Table \ref{tab:full-sweep}.

\subsection{Results} \label{sec_results}

We compare \ours~against two baselines on each corpus: the unmixed distribution, in which documents are sampled naively according to their frequency, and WebOrganizer, a classifier-based partitioning over a fixed topic taxonomy. Both methods are optimized using the same Olmix regression framework~\cite{chen2026olmixframeworkdatamixing} and trained using the same model architecture, so differences in performance can be attributed to the induced domains rather than the mixture procedure. 

\subsubsection{Bootstrap Sampling Tests} \label{sec_boots}

We first validate that \ours~ outperforms the natural distribution and WebOrganizer independent of run-level variation. We bootstrap sample the necessary $3(k+1)$ proxies from a pool of $4(k+1)$ per setting, optimize upon those, and then train proxy-scale models on these discovered optima. Since \citet{chen2026olmixframeworkdatamixing} show that proxy scale performance strongly rank-correlates with billion parameter performance on a similar task set, we use validation at the proxy scale to estimate variation at the billion parameter scale. 

\begin{figure}[h!]
    \centering
    \includegraphics[width=0.85\linewidth]{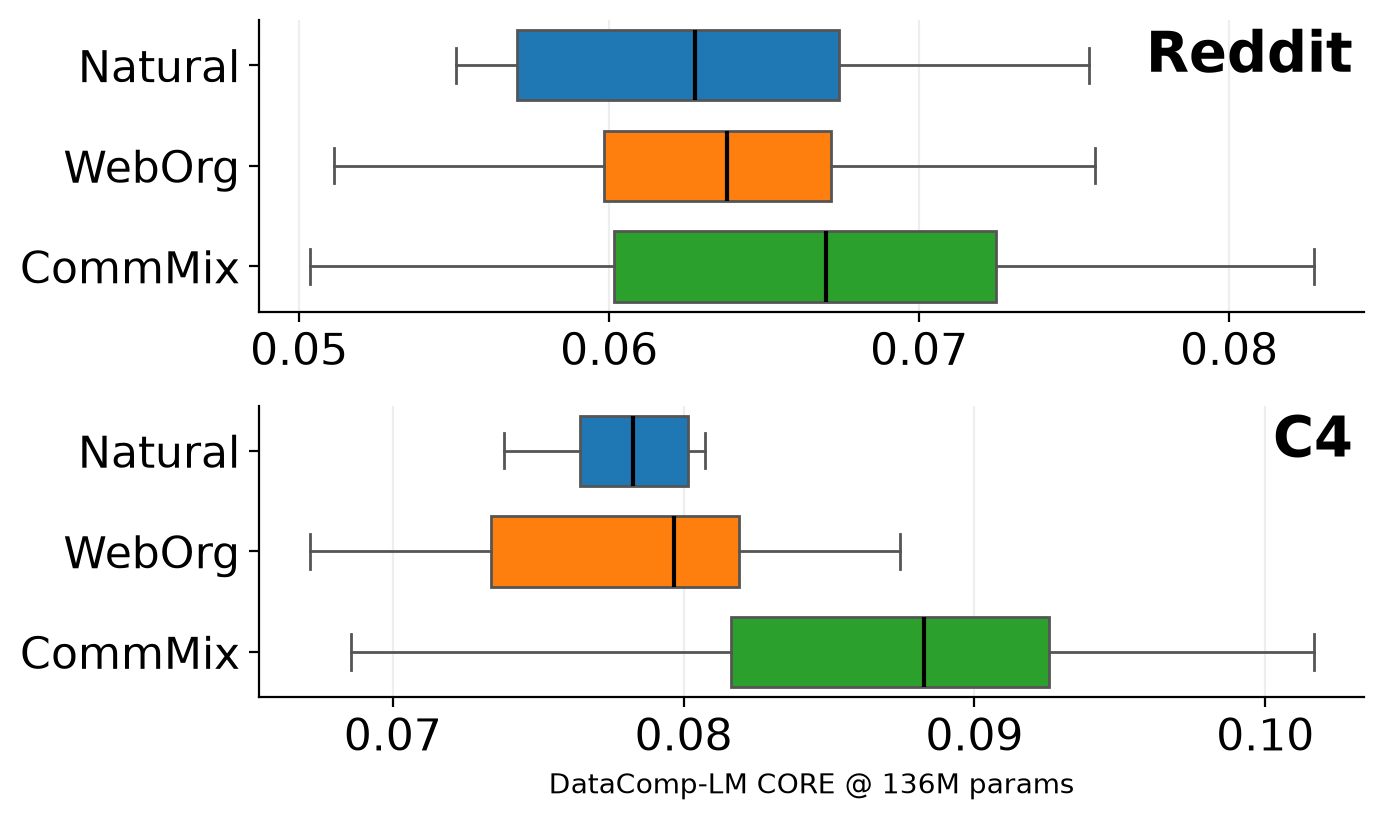}
    \caption{Box-and-whisker plots of our nineteen runs' CORE scores on the natural and bootstraps of WebOrganizer and \ours~for Reddit and C4.}
    \label{boot_bars}
\end{figure}

Figure \ref{boot_bars} compares bootstrapped runs of \ours~and WebOrganizer against different seeds of the natural distribution, with $n=19$ proxy-size runs per setting. On both corpora, \ours~ has the highest median, first quartile, third quartile, and maximum, albeit with a larger interquartile range and with their substantially larger maximums contributing larger ranges in general.

We test whether \ours~outperforms the natural distribution and WebOrganizer using one-sided Welch's $t$-tests \citep{welch} on means, and Mann-Whitney U tests (MWU) \citep{mwu} on whether \ours~tends to produce higher scores. Following \citet{Miller2019TheQF}, who argue that $\alpha$ should depend on how noisy and costly an experiment is, we set $\alpha=0.1$, since language model training is both.

\begin{table}[h!]
    \footnotesize
    \centering
    \sisetup{table-alignment-mode = marker, table-number-alignment = center}
    \begin{tabular}{ll|cc}
        \toprule    
         Setting & Comparison & Welch's $t$ & MWU\\
        \midrule
        Reddit & CM > Nat & \textbf{0.0596} & \textbf{0.0545}\\
        Reddit & CM > WO & \textbf{0.0955} & \textbf{0.0815}\\
        Reddit & WO > Nat & 0.3699 & 0.3325\\
        \midrule
        C4 & CM > Nat & \textbf{0.0004} & \textbf{0.0001}\\
        C4 & CM > WO & \textbf{0.0008} & \textbf{0.0010}\\
        C4 & WO > Nat & 0.3189 & 0.2625\\
        \bottomrule
    \end{tabular}
    \caption{$p$ values of statistical tests on CORE for the six samples. We opt for Welch's $t$ instead of Student's $t$ due to the unequal variance generated by the different settings, and Mann-Whitney U due to some work reporting proxy-large model correlations as rank-correlations \citep{chen2026olmixframeworkdatamixing}, while others as linear \citep{heineman2025signalnoiseframeworkreducing}. Sample size of $n=19$ was chosen as the highest odd number in our compute budget. CM abbreviates \ours~and WO WebOrganizer. Bold values indicate significance at $\alpha=0.1$.}
    \label{boot_pvals}
\end{table}

Table \ref{boot_pvals} confirms the hypotheses that \ours~has higher mean performance and tends to produce larger scores than WebOrganizer and the natural distributions. WebOrganizer, on the other hand, is not significantly greater than the natural.

The gap between \ours~and the two baselines is also larger in C4 than in Reddit. While we lack explicit means to attribute this to any one property, the maximum sequence length of 512 and necessary reduction of the few-shot counts (see Appendix \ref{reddit512} for more details) merit consideration.

\subsubsection{Billion Parameter Scale} \label{sec_billion}
Finally, we train 1.12B-parameter NanoChat models on the mixtures from our median-scoring bootstrap samples, to control for run variability in WebOrganizer and \ours. 

\begin{table}
  \centering
  \footnotesize
  %\resizebox{\columnwidth}{!}{%
  \begin{tabular}{llc}
    \toprule
    \textbf{Corpus} & \textbf{Method} & \textbf{CORE Score} \\
    \midrule
    \multirow{2}{*}{Reddit}
      & WebOrganizer & 0.1650 \quad (- 5.42\%)\\
      & \ours  & \textbf{0.1734} \quad (- 0.58\%) \\
      \midrule    \multirow{2}{*}{C4} 
      & WebOrganizer & 0.1659 \quad (+ 0.35\%)\\
      & \ours  & \textbf{0.1795} \quad (+ 8.56\%) \\ 
    \bottomrule
  \end{tabular}
  %}
  \caption{DCLM CORE scores for our 1.12B-parameter models trained on the medians of \ours~and WebOrganizer bootstraps (both optimized under Olmix). Parentheticals show percent change vs. a single random 1.12B parameter run on the unmixed distribution.}
  \label{billion_results}
\end{table}

Table \ref{billion_results} confirms these findings transfer to the billion parameter scale, with the smaller gap exhibited on the Reddit corpora being replicated (5.1\% relative difference), as well as the larger gap in the C4 corpora (8.2\%). We also compare both with respect to a 1.12B-parameter model trained on the natural distribution, however, since their proportions remain static and seed initialization cannot transfer across model sizes, we are given no way to select the median, nor findings such as \citet{chen2026olmixframeworkdatamixing} to rely upon for scaling performance transfer. We can only determine that it is drawn from said distribution which as categorized in Figure \ref{boot_bars}, from which there is substantially more overlap between \ours~and natural (allowing for sampling similar results) than the deviation seen in C4 (enabling greater relative improvement). 
\section{Discussion}
\begin{figure*}[t!]
    
    \centering
    \includegraphics[width=0.85\linewidth]{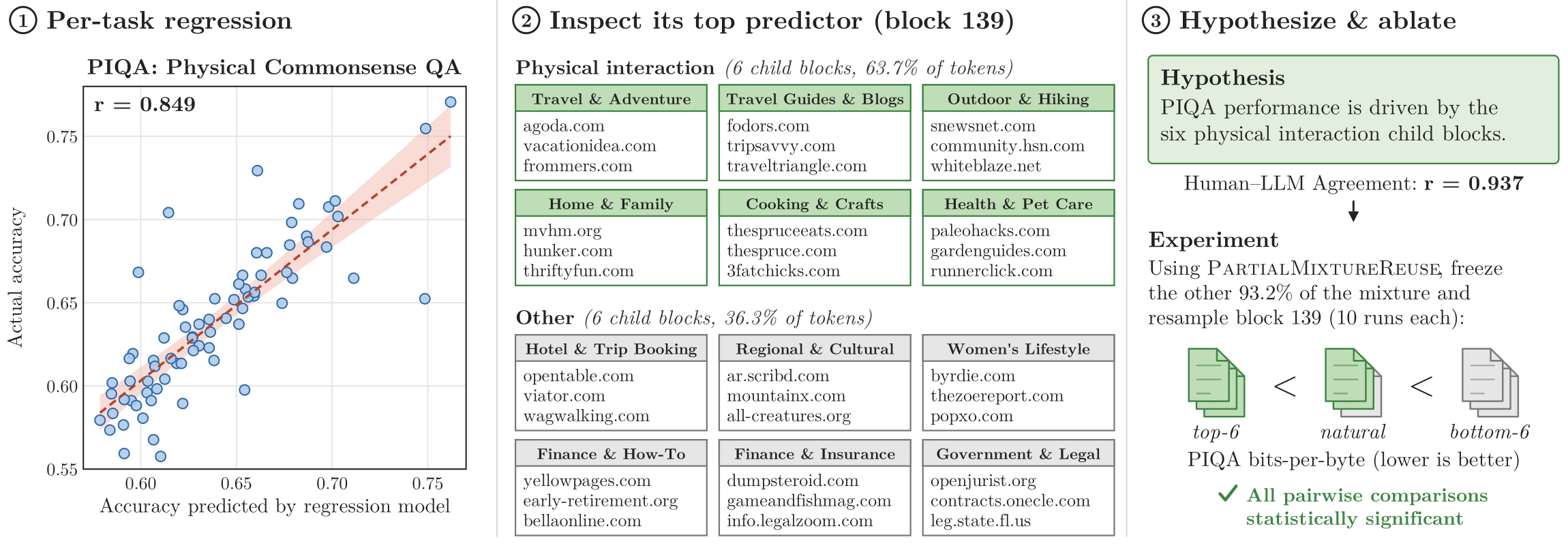}
    \caption{\ours's ability to not violate domain boundaries, and the high resolution of the nested stochastic block model enable high specificity analyses of per-task behavior. We demonstrate this on the PIQA task: 1) we achieve a log-linear regression with a strong correlation, 2) visualize its most significant predictor (and its 12 child blocks), and 3) use said visualization to hypothesize the mechanisms behind the task performance.}
    \label{interpret}
\end{figure*}

\subsection{Efficiency} \label{sec_eff}
The network construction and community detection steps are one-time costs that scale favorably relative to the mixture-optimization compute they enable. nSBM on either network ($\sim$10,000 nodes) is tractable on a single machine, with sub-quadratic complexity on sparse graphs. This is negligible compared to the cost of training the $3(k+1)$-model swarm at 5$\times$ Chinchilla, which is characteristic of the regression-based mixture methods we build on~\citep{regmixarxiv, chen2026olmixframeworkdatamixing}. WebOrganizer, in contrast, requires classifier inference over every document in the corpus, scaling linearly with corpus size rather than with metadata-network size, while embedding clustering approaches \citep{diao2025nemotronclimb} scale both linearly in terms of inference and embedding storage on disk.
For corpora with sufficient metadata structure, \ours's partitioning step is therefore lighter-weight than both classifier-based and embedding-based alternatives.

\subsection{Interpretability} \label{sec_interpret}
Both classifier and embedding based approaches treat data as unstructured, independent, and identically distributed. This discards any information about how data is distributed across its sources and thus burdens analysis of data-task relationships. 

In contrast, a \ours~partitioning is performed with respect to metadata boundaries; with no website or subreddit spanning multiple domains, associations with performance are explicit. 

The hierarchical clustering supports this. By the aggregation property of the Dirichlet distribution, proportions sampled from a Dirichlet over the leaves (the websites or subreddits in our experiments) also follow a Dirichlet over any of their ancestors, obtained by summing the proportions of each ancestor’s descendants. Swarming at a computationally feasible level therefore also can integrate on proportions at summed from any level of the hierarchy, including individual websites or subreddits. These proportions vary with downstream performance across the swarm and could support further investigation and regression at finer levels.

\subsubsection{Case Study - PIQA Ablations} \label{ablationstudy}
Figure \ref{interpret} illustrates these properties with our C4 results.
We obtain the best regression quality ($r =0.8492$) on PIQA \citep{Bisk2020}, a task of physical commonsense and interaction with the world. The strongest positive predictor of PIQA performance is block 139 at the second level of the hierarchy. We collect the websites in this block and each of its child blocks, and have Claude Sonnet 5 annotate each block with a title.

Qualitatively, we observe six of the child blocks (Travel \& Adventure, Home \& Family, Outdoor \& Hiking, Health \& Pet Care, Cooking \& Crafts, and Travel Guides \& Blogs) to consist of content about physical interaction with the world (i.e. outlining places to travel and tips therein, navigating the outdoors, cooking, and assembling arts and crafts), accounting for 63.7\% of the block's 996M tokens.

To examine validity, we prompted a human annotator and Claude Sonnet 5 with the twelve blocks, their top fifteen domains, and the generated titles, to rank the blocks based on how well they may influence the results of the PIQA task.
This yielded a correlation coefficient of $r=0.937$, suggesting that human and LLM intuitions are near perfectly aligned, and that \ours~may enable automated hypothesis generation into how model behavior relates to its pretraining data and the complex systems that said data originate from.

We perform a limited case study to validate the empirical relevance of the aforementioned hypothesis. First, motivated by \citet{chen2026olmixframeworkdatamixing}'s \textsc{PartialMixtureReuse} and its efficacy, we transfer the optimized solution for PIQA to a new setting: freezing the non-block 139 proportions (93.2\% of the tokens) and relearning block 139 with respect to its twelve child blocks. To test this, we draw a fixed corpus from the non-block 139 region, of size 93.2\% of the necessary tokens to train our 136M parameter proxy models, and then sample ten distinct corpora from the highest rated six blocks, lowest rated six blocks, and the natural block139 distribution respectively, for a total of thirty configurations.

\begin{table}[b!]
    \footnotesize
    \centering
    \sisetup{table-alignment-mode = marker, table-number-alignment = center}
    \resizebox{\columnwidth}{!}{%
    \begin{tabular}{lc|ccc}
        \toprule    
         Setting & $\mu, \sigma$ & vs. T6 & vs. 12 & vs. B6\\
        \midrule
        Top 6 & \textbf{0.859} & & $t=-2.61$ & $t=-6.51$\\
        & 0.003 & & $U=20$ & $U=0$\\
        All 12 & 0.863 & $t=2.61$ & &$t=-3.57$\\
        & 0.004 & $U=80$ & & $U=12$\\
        Bot. 6 & 0.867 &$t=6.51$ &$t=3.57$\\
        & 0.004 & $U=100$ & $U=88$\\
        \bottomrule
    \end{tabular}}
    \caption{PIQA bits-per-byte performance in the ten sampled corpora for each three variable settings. Expected behavior as indicated by the hypotheses was for the top six to outperform bottom six, which was validated, and all comparisons were significant at $\alpha=0.1$ with respect to both the one-tailed Student's $t$ test and Mann-Whitney U, with the top vs. bottom six being fully separated.}
    \label{ablations}
\end{table}

As seen in Table \ref{ablations}, we validate our hypothesis in the sampled settings. Not only are the comparisons in the expected direction (the top six block variant achieves lower BPB than the baseline and the baseline than the bottom 6), but each of these pairwise comparisons is statistically significant with respect to Student's $t$ and the Mann Whitney $U$ test. Moreover, each of the ten runs with the top six blocks outperforms each of the ten bottom six. 

These findings suggest that \ours~ may enable automated scientific discovery into model behavior and development; it partitions a corpus into sociolinguistically relevant regions that act as token-count weighted aggregations of real world complex systems---in this case websites and their content. Through swarm and regression, it examines these regions with respect to model behaviors (i.e. tasks). Then, it can apply the scientific method to convert correlational observations into empirical findings, applicable to studies or autonomous development.
\section{Conclusion}
\ours~achieves competitive performance with classifier-based methods and  improvement against the unmixed distribution without employing text classification or embedding inference (\S\ref{sec_results}). By respecting metadata boundaries, it is inherently interpretable (\S\ref{sec_interpret}), allowing high-resolution analysis of how individual regions drive model behavior, as demonstrated with the PIQA hypothesis generation and ablation (\S\ref{ablationstudy}).

Given its robustness (\S\ref{sec_boots}), scalability (\S\ref{sec_billion}), and efficiency (\S\ref{sec_eff}), \ours~makes the case for metadata based methods more broadly. Not only do they exhibit enough signal to be competitive, but they are attributable directly to the complex networks that generate these corpora, enabling new avenues in the science of language models as systems \citep{holtzman2023generativemodelscomplexsystems}, as well as extrinsic validation usable in the development of pretraining data classifiers and clustering.

Extensions of \ours~span validation of \textsc{MixtureReuse} across metadata networks, enabling faithful multi-corpora scaling, richer integration of text, replacing our $\gamma$ heuristic with a multilayer model of metadata and text \citep{multisbm}, and augmentation using synthetic data.
\section*{Limitations}

\paragraph{Single corpus at a time} 
\ours~ can only partition a single corpus at a time, a limitation inherited from its reliance on corpus-level metadata. As frontier-scale pretraining draws on many data sources, this restricts its applicability to settings in which the entire pretraining data follows a single metadata schema, which, excluding web crawls, makes most pretraining at this scale implausible. 
Mixture reuse~\cite{chen2026olmixframeworkdatamixing} can be considered a solution to this problem, since it allows for iterative mixing of different sources without requiring full recomputation, and our hierarchical partitioning allows for granularity at any compute budget. 
A thorough testing of this, however, is out of scope and compute budget, for this paper, and mechanics behind composing metadata networks in this way we leave to future work.

\paragraph{Choice of baselines} We compare against WebOrganizer and the unmixed distribution, but not against Nemotron-CLIMB~\cite{diao2025nemotronclimb}, another recent method that induces domains rather than inheriting them from a taxonomy.
This was infeasible according to our compute budget, since it requires embedding every document with a 400M-parameter model, storing these embeddings on disk, and clustering them. For Reddit, this amounts to roughly 1.4TB of embeddings, and for C4 1.3TB, along with inference costs rivaling the combined cost of every training run in the paper alone.

Its iterative pruning scheme, along with its prompt-filtering setups, has no direct counterpart in either our method or WebOrganizer, hindering the clarity of our experimental design. We therefore compare against the classification-based methods on the work we built upon (i.e. Olmix), and cite \citet{wettig2025organize}'s analysis showing its performance relative to embedding k-means.

\paragraph{Assortative-mixing assumption} 
\ours~ depends on metadata being assortatively mixed according to their text and this mixing pattern being strong enough for community detection to recover it. 
The means to properly quantify partition quality and its impact on data mixing would be best served through empirical evidence, as in running the entire pipeline across $\gamma$ values and filtering schemes, but this far exceeds what is feasible at our level of compute.
Instead we choose to rely upon an intrinsic heuristic of text-clustering quality, under the rationale that colinear or noisy dimensions naturally weaken any signal to be learned. Future work should investigate this relationship more comprehensively, such as inserting noise into partitioning to verify this hypothesis.
\section*{Ethical Considerations}

Our experiments use publicly available pretraining corpora: the Dolma versions of C4 \cite{raffel2023exploringlimitstransferlearning} and the Reddit Pushshift  \cite{Baumgartner_Zannettou_Keegan_Squire_Blackburn_2020} dataset, under their original terms of release. 
We thus inherit Dolma's quality and safety filters, which include 
deduplication, toxicity classification, and the removal of personally identifiable information~\cite{dolma}. No additional steps were applied to these. 

For C4, metadata consists of the domain-level CommonCrawl webgraph, which records only hyperlinks between websites and as a consequence contains no information about individuals. For Reddit, metadata consists of user-subreddit affiliation, aggregated to subreddit-level co-loyalty counts. 
No user-level records are retained in this aggregation, and networks thus cannot reidentify any user on their own.

\bibliography{01_bib}
\appendix

\section{Metadata Networks in Pretraining Corpora} \label{metadata}
Tables \ref{pile} and \ref{dolma} list metadata features qualitatively  determined to be likely to exhibit text assortativity from ThePile \citep{pile} and Dolma \citep{dolma} respectively.

\section{Reddit Sequence Length Distribution and DataComp-LM CORE Truncation} \label{reddit512}

With the vast majority of documents on Reddit being questions in posts or comments in threads, its distribution is skewed towards short sequence lengths. We observe this empirically in Table \ref{stats_reddit}, with the mean length being 200 tokens, and the 90th percentile being 327 tokens. This narrows our optimal sequence length to three options: 256, which truncates nearly one fifth of the corpus, 512, which truncates only 3\%, and 1024, which would leave only 2.7\% of the corpus to train at that scale. We chose to consider the effective sequence length of the model to be 512 following said rationale.

\begin{table}[h!]
    \centering
    \sisetup{table-alignment-mode = marker, table-number-alignment = center}
    \small
    \begin{tabular}{lc|lc}
        \toprule    
         & Token Length &  & Prop. of docs\\
        \midrule
        Median & 158 & $\leq 256$ & 82.2\%\\
        Mean & 200 & $\leq 512$ & 96.9\%\\
        90\% & 327 & $\leq 1024$ & 99.6\%\\
        95\% & 429 & $\leq 2048$ & $\sim$ 100\%\\
        99\% & 766 & $\leq 4096$ & $\sim$ 100\% \\        
        \bottomrule
    \end{tabular}
    \caption{Token count distribution and proportion of documents under thresholds from 2.8 million documents of Reddit Pushshift, shuffled and randomly sampled. Our tokenizer was a 65,536 vocabulary size Byte-Pair Encoding model trained on our Pushshift data.}
    \label{stats_reddit}
\end{table}

Following this design decision and data distribution, we truncate the number of few-shot examples in DataComp-LM CORE tasks to the maximum count such that at least 90\% of their final context length (including answers) is within 512 tokens. We apply this rather than a strict threshold or length-filtered subset for the following reasons:
\begin{outline}
\1 \textbf{Few-shot status}: We searched in increments of 5\% for the largest percentile that guaranteed that no tasks included as few-shot became zero-shot. At 95\% onwards, both SQuAD and AGIEval LSAT Analytical Reasoning subtasks become zero-shot. 
\1 \textbf{Task difficulty}: Filtering the tasks to include only the examples within our sequence length, or excluding tasks that regularly surpass it endangers the comparability of our CORE metrics broadly, as well as potentially the correlatability of our results at the larger scale due to less difficulty and therefore discriminability of performance. \citet{gpt3} suggest that performance at a lower few-shot tends to bound the higher few-shot, which may suggest that difficulty is not decreased in the aforementioned manner.
\1 \textbf{RoPE extrapolation}: NanoChat models are trained with RoPE embeddings \citep{su2023roformerenhancedtransformerrotary} which can theoretically extrapolate to longer sequence lengths, albeit noisily and with degradation. This makes the ones that exceed the sequence length theoretically possible while preserving the prior two criteria.
\end{outline}

\section{Hyperparameter Configurations for Community Detection}
\label{app:full-sweep}

Table~\ref{tab:full-sweep} reports the full hyperparameter sweep summarized in Section~\ref{tab:hyperparams}. For our nSBM results, community counts and $\gamma$ values at four hierarchy levels are given as slash-separated lists.

\begin{table*}
  \centering
    \small

  \begin{tabular}{lrcc}
    \toprule
    Name & Tokens (Billion) & Directed Edge & Multipartite Affiliation\\
    \midrule
    Pile-CC & 61.0 & (CC) & \na \\
    PubMed & 29.4 & (S2AG) & \na \\
    Books3 & 27.1 & \na & (ISBN $\rightarrow$ Dewey Dec., LoC Clsf.) \\
    OpenWebText2 & 16.9 & (URL $\rightarrow$ CC) & (Users, Subreddits) \\
    arXiv & 15.1 & (S2AG) & \na \\
    GitHub & 25.5 & (Software Imports) & (Contributors, Stars, Tags) \\
    Free Law & 13.7 & (Case Law) & \na \\
    Stack Exchange & 8.6 & \na & (Users, Subforums, Tags) \\
    USPTO & 6.1 & (Prior Art) & (Author, Company, Patent Clsf.) \\
    Gutenberg (PG-19) & 2.9 & \na & (Author, Subject, LoC Clsf.) \\
    OpenSubtitles & 3.5 & \na & (IMDB $\rightarrow$ Staff, Tags, Reviews, Lists) \\
    Wikipedia & 1.7 & (Wikilinks) & (Editors, Categories, Wikidata) \\
    DM Math & 2.1 & \na & \na \\
    Freenode IRC & 1.5 & \na & (Usernames, Channels) \\
    BooksCorpus2 & 1.7 & \na & (Smashwords Categories, Tags) \\
    EuroParl & 1.2 & \na & (Speaker, Setting, Party, EP Group, Nation) \\
    Hacker News & 1.0 & \na & (Users, Threads) \\
    YouTube Subs & 1.0 & (Related Tab) & (Acc. Metadata, Keywords) \\
    PhilPapers & 0.6 & (S2AG) & \na \\
    NIH ExPorter & 0.5 & (Papers $\rightarrow$ S2AG) & (PIs, Univs, Subject, Grant) \\
    Enron Emails & 0.2 & \na & (Email, Mailing List) \\
    \bottomrule
  \end{tabular}
  \caption{Network Structures within ThePile Datasets. Token counts are estimated from \citet{pile} at 4 UTF-8 bytes per token. CC: CommonCrawl Webgraphs, S2AG: Semantic Scholar Academic Graph \citep{s2ag}.}\label{pile}
\end{table*}

\begin{table*}
  \centering
  \small
  \begin{tabular}{lrcc}
    \toprule
    Name & Tokens (Billion) & Directed Edge & Multipartite Affiliation\\
    \midrule
    Common Crawl &  2,479 & (CC) & \na \\
    GitHub & 411 & (Software Imports) & (Contributors, Stars, Tags) \\
    Reddit &  89 & \na & (Users, Subreddits)\\
    Semantic Scholar & 70 & (S2AG) & \na \\
    Project Gutenberg & 6.0 & \na &(Author, Subject, LoC Clsf.) \\
    Wikipedia/Wikibooks & 4.3 & (Wikilinks) & (Editors, Categories, Wikidata) \\
    \bottomrule
  \end{tabular}

  \caption{Network Structures within the Dolma 1.0 datasets. Token counts are taken from \citet{dolma}. CC: CommonCrawl Webgraphs, S2AG: Semantic Scholar Academic Graph \citep{s2ag}.}\label{dolma}
\end{table*}

\begin{table*}
\small
\centering
\begin{tabular}{lcccccc}
    \toprule
    Dataset & Dir. & Wgh. & Threshold & SCC Size & Communities & Baker-Hubert $\gamma$\\
    \midrule
    Reddit & \xmark & \xmark & 1\%   & 9937 & 220/55/14/2    & 0.50/0.28/0.22/0.08 \\
    Reddit & \xmark & \xmark & 2.5\% & 9934 & 354/92/31/8    & 0.54/0.36/0.28/0.10 \\
    Reddit & \xmark & \xmark & 5\%   & 9909 & 354/99/40/12   & 0.54/0.36/0.26/0.14 \\
    Reddit & \xmark & \xmark & 7.5\% & 9805 & 396/111/38/10  & 0.40/0.32/0.22/0.14 \\
    Reddit & \xmark & \xmark & 10\%  & 9567 & 255/78/28/8    & 0.32/0.26/0.16/0.12 \\
    \midrule
    Reddit & \xmark & \cmark & 1\%   & 9937 & 9805/234/73/21   & -0.14/0.30/0.22/0.12 \\
    Reddit & \xmark & \cmark & 2.5\% & 9934 & 8971/323/102/40  & -0.04/0.32/0.16/0.10 \\
    Reddit & \xmark & \cmark & 5\%   & 9909 & 7909/280/82/25   & -0.04/0.24/0.18/0.10 \\
    Reddit & \xmark & \cmark & 7.5\% & 9805 & 6300/166/37/7    & 0.00/0.08/0.08/0.00 \\
    Reddit & \xmark & \cmark & 10\%  & 9567 & 5804/184/51/20   & 0.20/0.22/0.14/0.12 \\
    \midrule
    Reddit & \cmark & \xmark & 1\%   & 9823 & 214/54/16/3    & 0.50/0.26/0.12/-0.18 \\
    Reddit & \cmark & \xmark & 2.5\% & 8644 & \textbf{364/124/50/18}  & \textbf{0.60/0.42/0.30/0.28} \\
    Reddit & \cmark & \xmark & 5\%   & 5770 & 265/98/38/14   & 0.52/0.38/0.24/0.18 \\
    Reddit & \cmark & \xmark & 7.5\% & 2768 & 300/89/40/19   & 0.44/0.32/0.24/0.16 \\
    Reddit & \cmark & \xmark & 10\%  & 1134 & 266/75/28/10   & 0.34/0.24/0.16/0.04 \\
    \midrule
    Reddit & \cmark & \cmark & 1\%   & 9823 & 8995/239/74/26   & -0.04/0.22/0.12/0.06 \\
    Reddit & \cmark & \cmark & 2.5\% & 8644 & 5757/199/49/16   & 0.16/0.28/0.22/0.18 \\
    Reddit & \cmark & \cmark & 5\%   & 5770 & 76/33/13/3       & 0.38/0.18/0.12/0.08 \\
    Reddit & \cmark & \cmark & 7.5\% & 2768 & 107/41/17/8      & 0.34/0.22/0.14/0.10 \\
    Reddit & \cmark & \cmark & 10\%  & 1134 & 137/61/30/17     & 0.26/0.22/0.12/0.04 \\
    \midrule
    C4 & \cmark & \xmark & -- & 9369 & 177/33/7/3 & 0.15/0.19/0.17/0.11 \\
    C4 & \xmark & \xmark & -- & 9854 & \textbf{191/28/5} & \textbf{0.15/0.21/0.11} \\
    \bottomrule
  \end{tabular}
\caption{The hyperparameter search across the nested Stochastic Block Model (nSBM), directed edges, edge weights (for Reddit Jaccard for undirected, conditional probability for directed), edge weight thresholds, and hierarchy levels (4 reported, for C4 unweighted). These are evaluated with bigram KL divergence Baker-Hubert $\gamma$.
}\label{tab:full-sweep}
\end{table*}

\section{PIQA Study Annotator Guidelines} \label{annotation}
For our annotation experiment, the annotator (the first author) was supplied with the titles of each subblock, the top fifteen URLs by domain count for each, and prompted with a definition of the PIQA task and the Huggingface link to it to look through the task examples. They were also free to Google any of the URLs to gain familiarity with them.

After this was completed, they were prompted to rank these blocks from most to least utilizable in the PIQA task.

\end{document}